\documentclass[10pt,letterpaper]{article}

\usepackage{paperstyle}
\usepackage{float}
\usepackage{comment}
\usepackage{algorithm}
\usepackage{algpseudocode}

\algrenewcommand{\algorithmicrequire}{\textbf{Input:}}

\usepackage{amsmath,amsfonts,bm}

\def\eqref#1{equation~\ref{#1}}

\def\1{\bm{1}}

\DeclareMathAlphabet{\mathsfit}{\encodingdefault}{\sfdefault}{m}{sl}
\SetMathAlphabet{\mathsfit}{bold}{\encodingdefault}{\sfdefault}{bx}{n}

\newcommand{\pl}[1]{\textcolor{purple}{[PL: #1]}}

\usepackage[hidelinks]{hyperref}

\hypersetup{
    pdftitle={Zero Entropy Speculative Decoding},
    pdfauthor={Morris Yau, Percy Liang, Chris R\'e}
}

\newlength{\firstplotheight}

\title{Zero Entropy Speculative Decoding}

\author{
    Morris Yau \qquad Percy Liang \qquad Chris R\'e\\[5pt]
    Stanford University\\[3pt]
    \small Correspondence:
    \href{mailto:morrisy@stanford.edu}{morrisy@stanford.edu}
}

\date{}

\begin{document}
\maketitle
\begin{abstract}
In speculative decoding, a lightweight draft model proposes a sequence of tokens that a target model then verifies in parallel across the sequence dimension. A key challenge of speculative decoding is the entropy of the target can be large, the distribution is unpredictable, and therefore speculation is statistically challenging.  However, by fixing the random bits used for stochastic sampling, the target rollout becomes deterministic. In this work we investigate \textbf{Zero Entropy Speculative Decoding}, a natural class of inference algorithms that exploits this fixed randomness to accelerate speculation.  Our first algorithm, \textbf{Zero Entropy Speculation} (ZE), is an \textit{exact} decoding algorithm that conditions on the fixed randomness to construct its draft tree. On the ten benchmarks of the DFlash-2 model release for Muse Glimmer 30B on a single H100 GPU, ZE achieves $1.15\times$ the decoding throughput of DFlash-2.  Our second algorithm, \textbf{Monotone Zero Entropy Speculation} (MZE), relaxes exactness while providing a certifiable counterfactual guarantee: at every prefix of the returned sequence, the next committed token is at least as likely under the target model as the token the target would draw at that prefix using the fixed randomness. Across 2,111 prompts from ten modern benchmarks, MZE achieves a $1.32\times$ end-to-end decoding speedup over DFlash-2, whilst remaining within 1\% of exact decoding in aggregate benchmark accuracy.

\end{abstract}

\section{Introduction}
\label{sec:introduction}

Speculative decoding accelerates autoregressive generation by using a lightweight drafter to propose a continuation that the target model checks in parallel, allowing several tokens to be accepted in a single target pass~\citep{pmlr-v202-leviathan23a,chen2023acceleratinglargelanguagemodel}. Subsequent work has explored drafting with additional prediction heads~\citep{ankner2024hydra} or with a subset of the target model's layers~\citep{zhang2024draftverify}. DFlash uses a lightweight block diffusion model to propose multiple tokens in one forward pass~\citep{chen2026dflashblockdiffusionflash}. Tree-based methods propose several possible continuations and use tree-structured attention to evaluate them together~\citep{spector2023staged,Miao_2024,li2024eagle2fasterinferencelanguage,chen2025sequoiascalablerobusthardwareaware}.

For stochastic generation, Leviathan et al.\ and Chen et al.\ independently developed an acceptance-correction scheme that preserves the target distribution. At a fixed prefix, let $p$ and $q$ denote the target and draft distributions. Given a draft token $Y\sim q$, the scheme accepts $Y$ with probability $\min\{1,p_Y/q_Y\}$. On rejection, it draws a replacement token $i$ with probability proportional to $(p_i-q_i)_+=\max\{p_i-q_i,0\}$. The returned token $X\sim p$ agrees with the draft token with probability
\begin{equation}
    \Pr[X=Y]
    = 1-\operatorname{TV}(p,q),
    \label{eq:intro:maximal-coupling}
\end{equation}
where $\operatorname{TV}(p,q)=\tfrac12\sum_i|p_i-q_i|$. The scheme realizes a maximal coupling of $p$ and $q$, attaining the largest possible probability of agreement. However, that does not mean the coupling is optimal for every draw of the random bits used for stochastic sampling~\citep{daliri2025coupling,rowan2025listlevel}.  

\paragraph{Verification budget and draft trees.}
A critical resource in speculative decoding is the \emph{verification budget}, the number of token positions evaluated in a single target pass. For DFlash-2 on Muse Glimmer 30B, the verification budget is 16, a convention we retain throughout our experiments.
Rather than proposing a single continuation, the drafter can propose multiple continuations, increasing the likelihood of accepting a long sequence of tokens. These continuations can be organized into a tree, sharing common prefixes ~\citep{spector2023staged,Miao_2024,li2024eagle2fasterinferencelanguage,chen2025sequoiascalablerobusthardwareaware}. The challenge is thus to design tree-construction and coupling rules that maximize the expected acceptance length for a fixed verification budget.

\paragraph{Conditioning the drafter on fixed randomness.}
Fix the target, prompt, and sampling rule. Before generation, draw a random bit string, which we call the \emph{fixed randomness}. It specifies independent uniforms $U_{t,i}\sim\mathrm{Uniform}(0,1)$ for each output position $t$ and vocabulary token $i$. At a prefix $x_{<t}$, let $p$ and $q$ denote the target and draft distributions, and write $U_t=(U_{t,i})_i$. We consider the exponential-race sampling rule~\citep{kobus2025races}, defined by the transformation
\begin{equation}
    \Phi(p;U_t)_i = U_{t,i}^{1/p_i},
    \label{eq:intro:phi}
\end{equation}
The key property of this transformation is that, for any fixed distribution $p$,
\begin{equation}
    \Pr_{U_t}\left[\arg\max_j\Phi(p;U_t)_j=i\right]=p_i.
\end{equation}
Once the randomness is fixed, target generation is deterministic: at each prefix, the next target token is $z_t=\arg\max_i\Phi(p;U_t)_i$.
Before evaluating the target, the drafter can predict this token by computing $\arg\max_i\Phi(q;U_t)_i$. If $p=q$, the predictions agree for every realization of the randomness.

\citet{daliri2025coupling} develop drafter-invariant speculative decoding using communication-free couplings with public randomness. \citet{kobus2025races} study speculative sampling through exponential races and their connection to channel simulation. Parallel Token Prediction exposes sampling randomness as a model input so that future tokens can be predicted conditional on that randomness~\citep{draxler2026parallel}. Concurrent work also uses sampling randomness to construct draft trees. Closest to our setting, DICE adds fixed Gumbel perturbations to scaled draft logits and uses the resulting scores to rank paths in a speculative tree~\citep{zeng2026dice}. 

\paragraph{Zero Entropy Speculation.}
We define Zero Entropy Speculation (ZE), a natural family of algorithms that condition the draft distribution on the fixed randomness.  Our contribution is a simple tree-construction rule: ZE replaces each draft probability $q_i$ with a normalized weight

\begin{equation}
    \Phi_\beta(q;U_t)_i
    \propto U_{t,i}^{\beta/q_i},
    \qquad \beta>0,
    \label{eq:intro:phi-beta}
\end{equation}
assigning zero weight when $q_i=0$, and ranks paths by the product of these weights. ZE builds the tree best-first, repeatedly adding the highest-scoring continuation whose parent is already in the tree. For every $\beta>0$, $\Phi_\beta$ has the same maximizer as $\Phi$; increasing $\beta$ concentrates more weight on this token.

\begin{figure}[htbp]
    \centering
    \makebox[\linewidth][c]{%
        \includegraphics[width=1.0\linewidth]{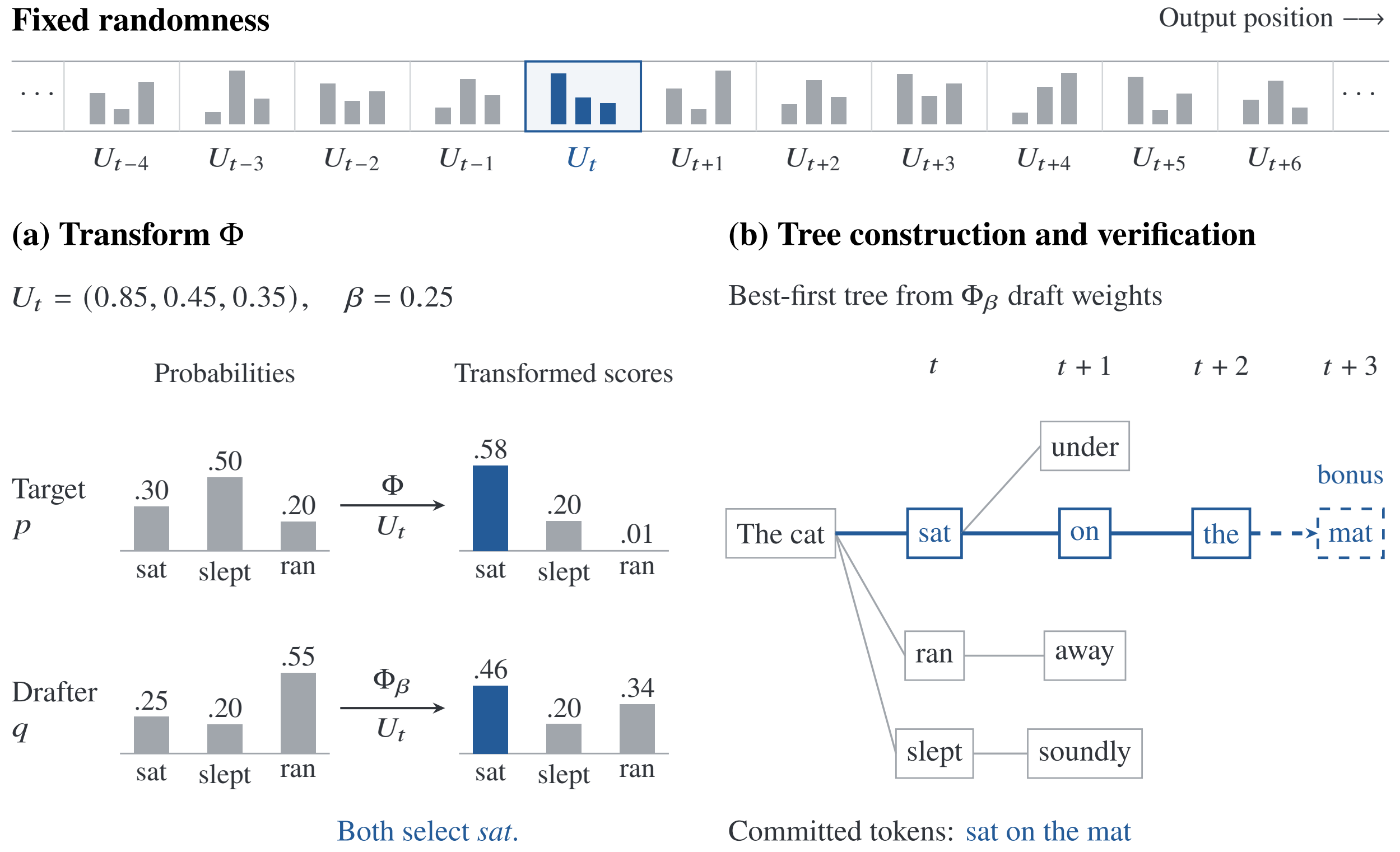}%
    }
    \caption{\textbf{Zero Entropy Speculation (ZE).}
    At each position, the target and drafter share the same fixed
    randomness. The transformation $\Phi$ determines the target draw, while
$\Phi_\beta$ transforms the drafter probabilities used to construct
the best-first tree.
    The target evaluates the entire tree in parallel.
    Starting from the root, ZE follows the path matching
    the target's prescribed draws, committing the longest
    matching prefix and appending the first unmatched target
    draw as a bonus token.}
    \label{fig:zero-entropy-algorithm}
\end{figure}

The target verifies these proposals against its own exponential-race draws using the same fixed randomness. Starting from the root, ZE follows matching tokens and appends the first target draw missing from the current node's children as a \emph{bonus token} (Figure~\ref{fig:zero-entropy-algorithm}). Put another way, for any choice of the fixed randomn tape, ZE reproduces the target rollout defined by that tape. 

\paragraph{Monotone Zero Entropy Speculation}
Exact reproduction of the target draw is one possible requirement. Can a weaker certificate enable faster generation while retaining task performance? We introduce Monotone Zero Entropy Speculation (MZE), which permits a controlled departure from the target draw. At every step, MZE may keep the token selected by the fixed randomness or replace it with an equally or more probable token under the target model. Colloquially, 

\begin{quote}
\textit{
Monotonicity: What is the next word you would say? Either I predict it correctly,
or I give you another word you were at least as likely to say.}
\end{quote}

\begin{figure}[htbp]
    \centering
    \makebox[\linewidth][c]{%
        \includegraphics[width=1.0\linewidth]{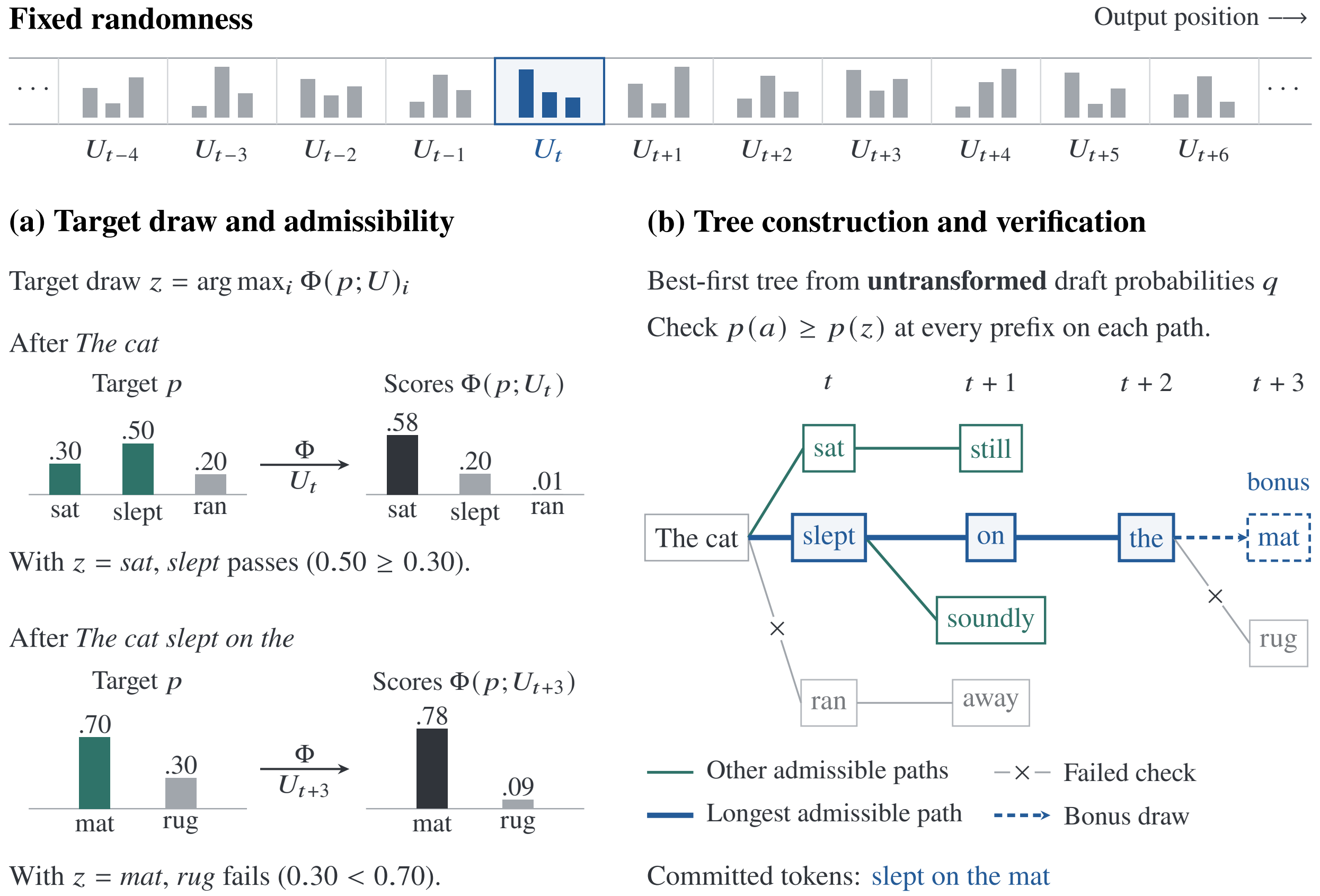}%
    }
    \caption{\textbf{Monotone Zero Entropy Speculation (MZE).}
    A best-first tree is constructed using the untransformed
    drafter probabilities. At each prefix, let $p$ be the target distribution. The fixed randomness
    determines the target draw
    $z=\arg\max_i\Phi_\beta(p;u_t)_i$.
    A proposed token $a$ is admissible if $p(a)\geq p(z)$,
    where both probabilities are evaluated under the original
    target distribution at the same prefix.
    Among all paths satisfying the monotone certificate,
    MZE selects the longest, highlighted in blue, and appends
    the prescribed target draw at its endpoint as a bonus token.
    }
    \label{fig:monotone-zero-entropy-algorithm}
\end{figure}

 MZE commits the longest path from the root on which every token satisfies the above monotonicity condition, then appends the prescribed target draw at its endpoint as a bonus token (Figure~\ref{fig:monotone-zero-entropy-algorithm}). MZE relaxes distributional exactness, and its effect on solution quality is the empirical question we evaluate.

\paragraph{Connection to verifiable inference.}
With the random tape fixed, one target prefill of the generated sequence suffices to check either certificate. Related systems check tokens using synchronized seeds~\citep{karvonen2025difr}, verify intermediate activations via prefill~\citep{ong2025toploc,wang2025verillm}, or replay token windows under a fixed numerical schedule~\citep{gond2026llm42}.

\paragraph{Performance on Muse Glimmer 30B.}
Our evaluation uses the released DFlash-2 drafter for Muse Glimmer 30B~\citep{inco2026dflash2}. On the matched release evaluation panel for a single NVIDIA H100, the geometric mean of the plotted ZE throughput ratios is $1.15\times$ relative to DFlash-2, with equal weight per benchmark. Across 2,111 randomly selected prompts from ten modern benchmarks, including SuperGPQA, LiveCodeBench-v6, and MMLU-Pro, the end-to-end comparison gives MZE a $1.32\times$ decoding speedup over DFlash-2, with aggregate benchmark accuracy within $0.85\%$ percentage points of exact decoding. End-to-end latency is the key metric here because changing the decoding rule can change both token throughput and response length.

\begin{figure}[H]
    \centering
    \makebox[\linewidth][c]{%
        \includegraphics[width=1.0\linewidth]{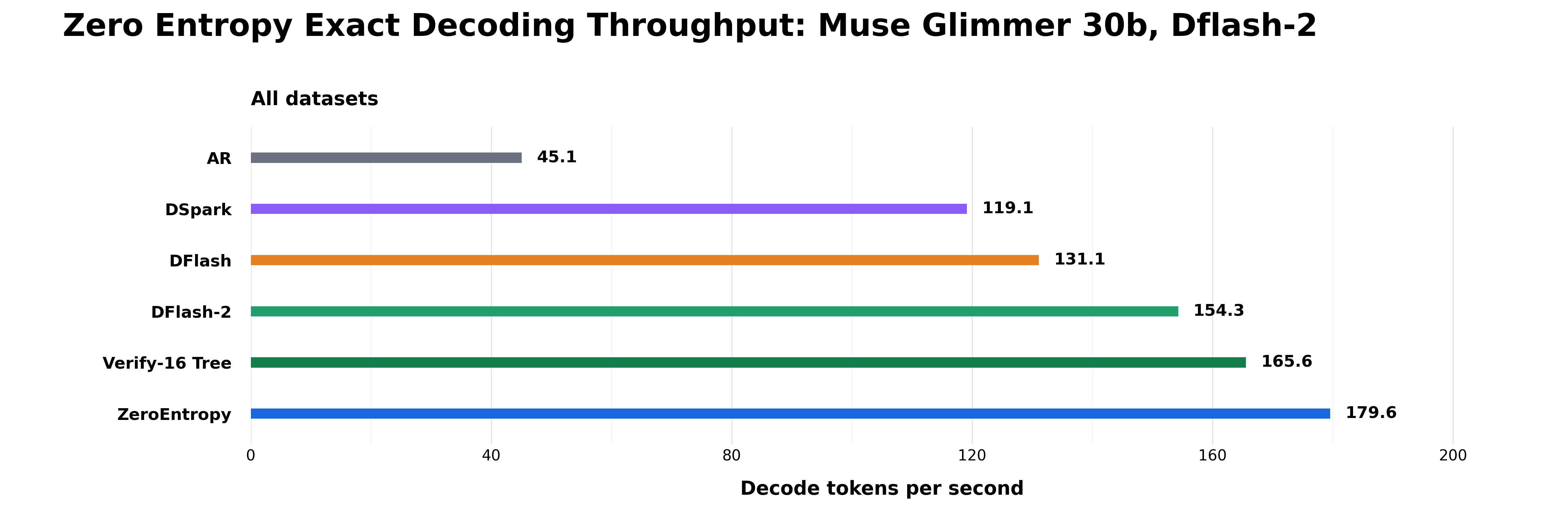}%
    }
    \caption{\textbf{Exact decoding throughput on Muse Glimmer 30B.}
Across 3,229 prompts from ten benchmarks, aggregate throughput on a
single H100 is 179.6 tokens/s for ZE ($\beta=0.25$), 165.6 for
Verify-16 Tree, and 154.3 for DFlash-2.  See Fig \ref{fig:muse-speedup-results} for breakdown by benchmark.  }
    \label{fig:muse-speedup}
\end{figure}

\section{Methods}
\label{sec:methods}
In this section we introduce the methods for Zero Entropy Speculation (ZE) and Monotone Zero Entropy Speculation (MZE) in detail.  In particular, we will refer to the guarantee on the rollout as a \textit{certificate} be it exact decoding or monotonicity.  

\subsection{Fixed randomness and certificates}
\label{sec:methods:certificates}
A drafter $\mathsf P$ generates a rollout, and a
\emph{target} $\mathsf V$ checks it using trusted access to the
target model. Before generation, the request fixes the target
weights $\theta$, random bit string $r$, and \emph{certificate
predicate} $C$. The drafter returns a sequence $x$, and the target
evaluates $C(\theta,r,x)$, which returns either \text{ACCEPT} or
\text{REJECT}. The certificate specifies the guarantee on the
returned sequence; the drafter chooses how to generate it.
We suppress the fixed prompt in the notation.
\paragraph{Fixed-randomness sampling.}
The random string specifies uniforms
$u_{t,i}\sim\mathrm{Uniform}(0,1)$, sampled independently across
output positions $t$ and vocabulary tokens $i$ before generation
and then held fixed. Write $u_t=(u_{t,i})_i$ and let $r_t$ be the
randomness assigned to position $t$. We define
\begin{equation}
    z_t=\arg\max_i\Phi(p;u_t)_i
       =\arg\max_{i:p_i>0}\frac{\log u_{t,i}}{p_i},
    \label{eq:methods:sampler}
\end{equation}
with a fixed rule for ties. This is the exponential-race sampler:
for any fixed probability vector $p$, independently sampled
uniforms give $z_t\sim p$~\citep{kobus2025races}.
An equivalent implementation uses
$\arg\max_{i:p_i>0}\{\log p_i-\log(-\log u_{t,i})\}$,
the Gumbel-max rule~\citep{daliri2025coupling}.
The index $t$ always denotes a position in the full output
sequence. All proposals for that position use the same fixed
uniforms.

\paragraph{Certificates.}
For a returned rollout $x=(x_1,\ldots,x_T)$, let
\begin{equation}
    p_t=p_\theta(\cdot\mid x_{<t}),
    \qquad z_t=\arg\max_i\Phi(p_t;u_t)_i.
    \label{eq:methods:counterfactual}
\end{equation}
Thus $z_t$ is the token prescribed by the target and fixed
randomness at the submitted prefix. Our two certificates are
\begin{align}
    C_{\mathrm{ZE}}(\theta,r,x)=\text{ACCEPT}
    &\iff x_t=z_t\quad\forall t,
    \label{eq:methods:ze-certificate}\\
    C_{\mathrm{MZE}}(\theta,r,x)=\text{ACCEPT}
    &\iff p_t(x_t)\geq p_t(z_t)\quad\forall t,
    \label{eq:methods:mze-certificate}
\end{align}
with \text{REJECT} otherwise. ZE is \textit{exact}, and requires the prescribed target
token at every position. MZE allows that token to be replaced by
an equally or more probable token under the target. Each
comparison uses the actual committed prefix, so subsequent
counterfactual draws account for any earlier replacements.
This is a local probability guarantee; its effect on task accuracy
is evaluated empirically.
\section{Zero Entropy Speculation}
\label{sec:methods:ze}

ZE uses the fixed randomness to guide speculation. For a draft
distribution $q$ given a candidate prefix, define
\begin{equation}
    \Phi_\beta(q;u_t)_i
    =\frac{\exp(\beta\log u_{t,i}/q_i)}
    {\sum_{j:q_j>0}\exp(\beta\log u_{t,j}/q_j)},
    \qquad \beta>0,
    \label{eq:methods:phi}
\end{equation}
where $t$ is the position of the proposed next token and
$\Phi_\beta(q;u_t)_i=0$ when $q_i=0$. The highest-scoring token
is exactly $\arg\max_i\Phi(q;u_t)_i$. Thus $\beta$ changes the concentration
of the scores without changing the prescribed draft draw. The motivation for the parameter $\beta$ is to not only condition on the fixed randomness, but also balance it against the untransformed draft distribution.  For instance, if $\beta = \infty$ the draft distribution becomes a point mass on a single continuation just as it is for the target -- a mistake in predicting the first target token would be fatal as there is no additional mass allocated for alternative first tokens.         

\begin{algorithm}[H]
\caption{Zero Entropy Speculation (ZE): one round}
\label{alg:ze}
\begin{algorithmic}[1]
\Require Current output prefix $x$, target $p_\theta$, drafter $q$, fixed randomness $r$
\Require \textbf{Verification budget $K=16$} (including the anchor), score parameter $\beta>0$

\State Initialize the draft tree $\mathcal T$ with root $x$
\State At each candidate prefix, transform the draft probabilities using $\Phi_\beta(q;u_t)$
\State Score each candidate path by the product of its transformed token weights
\State Grow $\mathcal T$ by repeatedly adding the highest-scoring candidate whose parent is already in $\mathcal T$, up to $K-1$ proposed tokens
\State Compute $p_v$ for every node $v$ in $\mathcal T$ by target tree prefill
\State $v\gets x$
\Loop
    \If{$v$ ends at EOS or the output limit}
        \State \Return $v$
    \EndIf
    \State $t\gets |v|+1$
    \State $z\gets \arg\max_i\Phi(p_v;u_t)_i$
    \If{$v$ has no child labeled $z$}
        \State \Return $v$ followed by $z$ \Comment{Append the bonus token}
    \EndIf
    \State $v\gets$ the child of $v$ labeled $z$
\EndLoop
\end{algorithmic}
\end{algorithm}

\paragraph{Draft Tree}  The draft tree is a set of continuations the drafter predicts that is then verified by the target which selects an exact sample.  Each tree node represents the current prefix followed by the
proposed tokens on the path to that node; its children represent
possible next tokens. Best-first construction scores each path
by multiplying its per-token scores and repeatedly adds the
highest-scoring candidate whose parent is already in the tree,
up to $K-1$ proposed tokens, where $K$ is the verification budget including the anchor. ZE uses $\Phi_\beta$ as these scores.
A target tree-prefill pass computes the next-token distribution
at every tree prefix, including the root and leaves.
In the algorithms, $\mathcal T$ denotes this tree; each node $v$
denotes its full output prefix, and $p_v=p_\theta(\cdot\mid v)$.
The root is the current rollout $x$, so $|v|+1$ is the next
output position. Neither tree construction nor token commitment
extends past an end-of-sequence (EOS) token or the output limit.

Algorithm~\ref{alg:ze} describes one round of generation. ZE starts from the prompt and repeats the rounds from
the updated prefix. ZE follows the prescribed target tokens
through the tree, then appends one additional prescribed token
at the endpoint. This \emph{bonus token} uses the target
distribution already computed there. If the first prescribed
token is absent from the tree, the matched path is empty and
the round commits only that token.

\section{Monotone Zero Entropy}
\label{sec:methods:mze}

MZE builds its best-first tree using the \emph{untransformed
drafter probabilities}. It uses the fixed randomness when
checking which branches satisfy the monotone certificate.
At each tree prefix, let $p$ be the target distribution and
$z=\arg\max_i\Phi(p;u_t)_i$ its prescribed draw. A proposed next token $a$
is admissible exactly when $p(a)\geq p(z)$.

MZE selects the longest path starting at the root for which
every proposed token is admissible.  We choose the longest path as it maximizes tokens per second throughput which is a natural heuristic for progress. 

Among equally long paths,
it chooses the one whose final node was inserted first during
best-first construction. The path may end at any tree node,
and the empty path is allowed. MZE then commits the selected
path and a bonus token prescribed by the target at its endpoint.
Algorithm~\ref{alg:mze} summarizes one round.

\begin{algorithm}[H]
\caption{Monotone Zero Entropy (MZE): one round}
\label{alg:mze}
\begin{algorithmic}[1]
\Require Current output prefix $x$, target $p_\theta$, drafter $q$, fixed randomness $r$
\Require \textbf{Verification budget $K=16$} (including the anchor)
\State $\mathcal T\gets$ best-first tree rooted at $x$, using untransformed $q$ and at most $K-1$ proposed tokens
\State Compute $p_v$ for every node $v$ in $\mathcal T$ by target tree prefill
\For{each node $v$ in $\mathcal T$ before EOS and the output limit}
    \State $t\gets |v|+1$; \quad $z_v\gets \arg\max_i\Phi(p_v;u_t)_i$
    \For{each child of $v$ labelled $a$}
        \State Mark its incoming edge if $p_v(a)\geq p_v(z_v)$
    \EndFor
\EndFor
\State $v\gets$ a deepest node reachable from the root using only marked edges;
       allow the root itself
\State Break equal-depth ties by earliest best-first insertion
\If{$v$ ends at EOS or the output limit}
    \State \Return $v$
\EndIf
\State \Return $v$ followed by $z_v$ \Comment{Append the bonus token}
\end{algorithmic}
\end{algorithm}

\newpage

\paragraph{Theorem (Certificate correctness).}
\emph{For every fixed target $\theta$ and random string $r$,
ZE and MZE produce rollouts accepted by $C_{\mathrm{ZE}}$
and $C_{\mathrm{MZE}}$, respectively. ZE agrees token for
token with target sampling using the same randomness,
and is therefore distributionally exact under the prescribed
independent random-tape law.}

\par\vspace{6pt}
\noindent \emph{Proof.}
Every token on the selected path satisfies the corresponding
certificate by construction, and the bonus token is the
prescribed target draw, which satisfies both certificates.
These conditions hold at every committed prefix, so the
target accepts; induction implies the ZE rollout is equivalent to target sampling under the same randomness.
\hfill$\square$

\section{Results}
In this section we report results for ZE and MZE for exact decoding and end to end decoding respectively.  For MZE, we also report the impact on benchmark accuracy.  

\subsection{Zero Entropy Results}
\label{sec:muse-results}
\paragraph{Experimental setting.}
We study Muse Glimmer 30B using the DFlash-2 drafter released by
Inco AI~\citep{inco2026dflash2}. We follow the target sampling
configuration of the release, using temperature $1$, top-$k=64$,
top-$p=0.95$, and high reasoning strength. Our experiments use a
single NVIDIA H100 80GB GPU, BF16 precision, and batch size one.
We use a verification budget of 16 positions, comprising one
committed anchor and up to 15 proposed tokens, and set $\beta=0.25$
for Zero Entropy Speculation (ZE). We consider two evaluation
batteries: one for exact decoding throughput and another for
end-to-end decoding speed and benchmark performance.

\paragraph{Exact decoding throughput.}
Figure~\ref{fig:muse-speedup} compares autoregression, DSpark~\citep{cheng2026dsparkconfidencescheduledspeculativedecoding},
DFlash, DFlash-2, Verify-16 Tree, and ZE across 3,229 matched
problems from ten benchmarks: GSM8K, HumanEval, MBPP, MATH-500,
MT-Bench, AIME 2025, GPQA Diamond, LiveCodeBench v6, Arena-Hard v2,
and AlpacaEval. Generation ends at EOS or 4,096 output tokens.
Decode throughput is defined as the total number of committed
decode tokens divided by the total decoding time, excluding prompt
prefill and the initial target token. Capped responses remain
included in the aggregate. Across all ten benchmarks, the plotted
throughput of ZE exceeds that of DFlash-2 and Verify-16 Tree.
The geometric mean throughput ratios, weighting each benchmark
equally, are $1.153\times$ relative to DFlash-2 and $1.087\times$
relative to Verify-16 Tree. The advantage over DFlash-2 ranges
from $1.117\times$ on MBPP to $1.178\times$ on AlpacaEval; relative
to Verify-16 Tree, it ranges from $1.072\times$ on GSM8K to
$1.103\times$ on MBPP.

\begin{figure}[H]
    \centering
    \makebox[\linewidth][c]{%
        \hspace*{0.3cm}
        \includegraphics[width=1.1\linewidth]{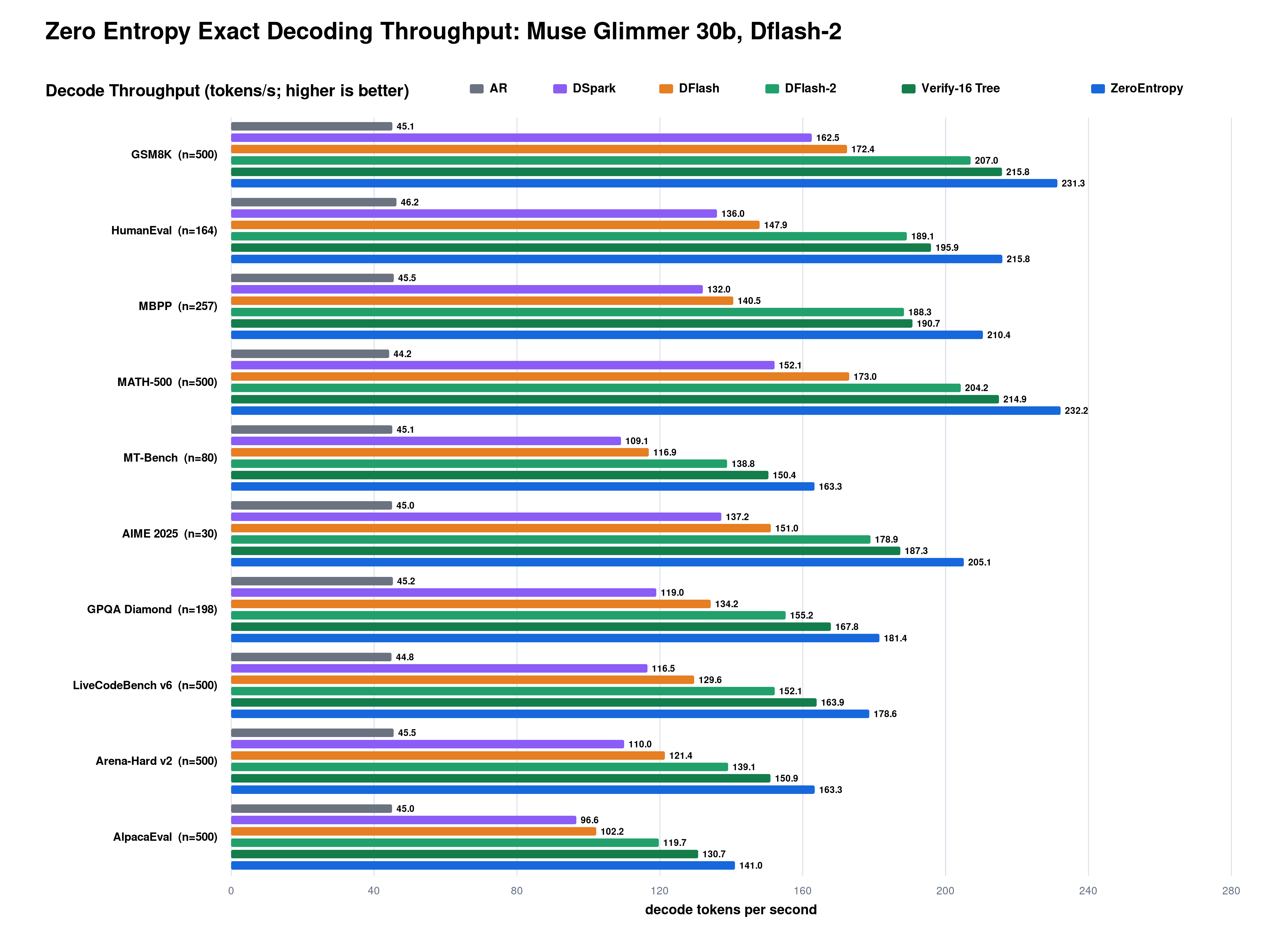}%
    }
    \caption{\textbf{Exact decoding throughput.}
    Decode-only throughput for autoregression, DSpark, DFlash,
    DFlash-2, Verify-16 Tree, and ZE ($\beta=0.25$) on 3,229 matched
    problems across ten benchmarks. Throughput excludes prompt
    prefill and the initial target token and includes capped
    responses. The geometric mean of the plotted throughput ratios
    across benchmarks is $1.153\times$ over DFlash-2 and
    $1.087\times$ over Verify-16 Tree.}
    \label{fig:muse-speedup-results}
\end{figure}

\subsection{Monotone Zero Entropy Results}
\begin{figure}[!htbp]
    \centering
    \includegraphics[width=1.0\linewidth]{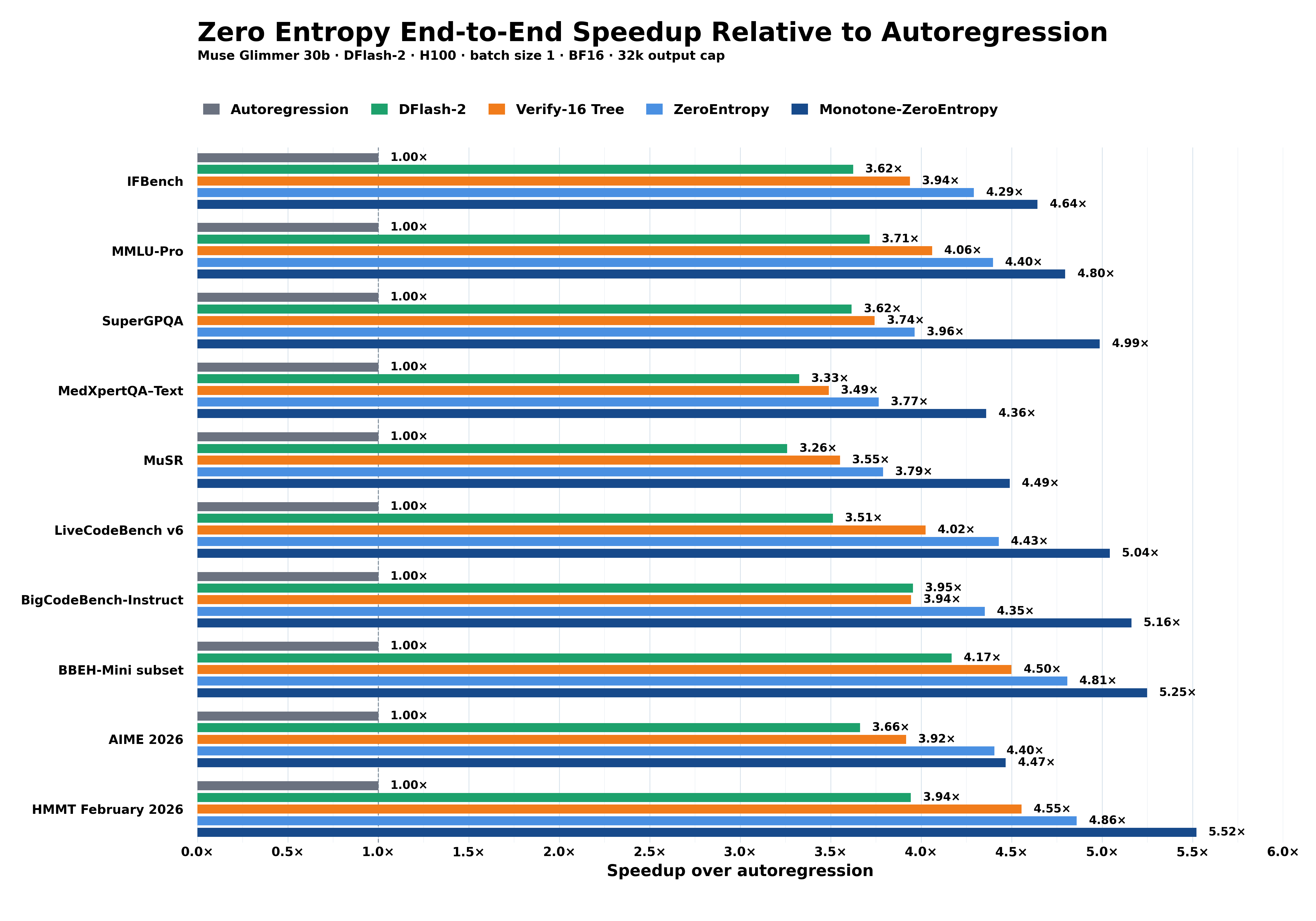}
    \caption{\textbf{End-to-end decoding speedup.}
    Speedups relative to autoregression across 2,111 prompts from
    ten benchmarks. Autoregression is normalized to $1\times$ on
    each benchmark. The comparison accounts for up to 32,000
    generated tokens, excluding prompt prefill and initial
    target-token production from decoding time. MZE has an
    equal-dataset geometric mean speedup of $1.324\times$ over
    DFlash-2 and $1.227\times$ over Verify-16 Tree.}
    \label{fig:muse-e2e-speedup}
\end{figure}

\paragraph{End-to-end evaluation.}
We select ten established benchmarks spanning instruction following,
general and specialized question answering, multistep reasoning,
code generation, and competition mathematics. The evaluation
battery contains 2,111 prompts: 256 each from IFBench, MMLU-Pro,
SuperGPQA, MedXpertQA--Text, MuSR, LiveCodeBench v6,
BigCodeBench-Instruct, and BBEH-Mini, together with all 30 problems
from AIME 2026 and all 33 problems from HMMT February 2026.
The comparison uses a fixed prompt manifest. Figure~\ref{fig:muse-e2e-speedup}
presents end-to-end decoding speedups for autoregression, DFlash-2,
Verify-16 Tree, ZE, and Monotone Zero Entropy (MZE), accounting
for up to 32,000 output tokens, including reasoning. Unlike token
throughput, end-to-end decoding speed depends on both the rate of
token generation and the length of the generated response. Speedup
is defined relative to the time required to decode a response,
excluding prompt prefill and initial target-token production.

\paragraph{End-to-end decoding speed.}
ZE has a geometric mean speedup of $1.170\times$ over DFlash-2
and $1.084\times$ over Verify-16 Tree in
Figure~\ref{fig:muse-e2e-speedup}. MZE has the largest plotted
speedup on every benchmark, with geometric mean speedups of
$1.324\times$ over DFlash-2, $1.227\times$ over Verify-16 Tree,
and $4.858\times$ over autoregression. Relative to DFlash-2,
the MZE speedups range from $1.220\times$ on AIME 2026 to
$1.436\times$ on LiveCodeBench v6. Relative to Verify-16 Tree,
they range from $1.141\times$ on AIME 2026 to $1.332\times$ on
SuperGPQA. All geometric means in this paragraph weight the ten
benchmarks equally.

\begin{figure}[!htbp]
    \centering
    \includegraphics[width=0.7\linewidth]{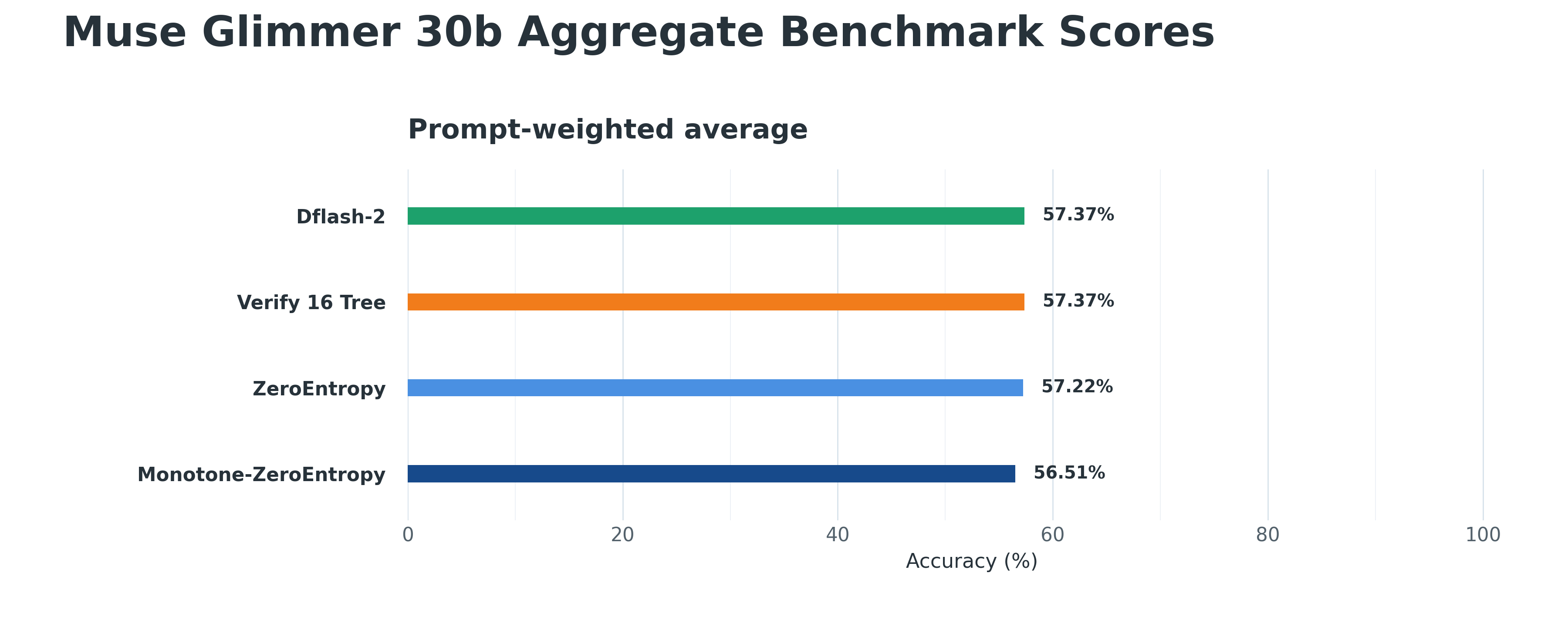}
    \caption{\textbf{Aggregate benchmark accuracy.}
Fraction of the 2,111 problems answered correctly across ten
benchmarks, using each benchmark's own grading criteria.
MZE answers 1,193 problems correctly, compared with 1,211
for both DFlash-2 and Verify-16 Tree, a difference of
$0.85$ percentage points.}
    \label{fig:muse-aggregate-score}
\end{figure}

\paragraph{Aggregate benchmark performance.}
Benchmark accuracy complements the decoding speed comparison.
DFlash-2, Verify-16 Tree, and ZE are distributionally exact, so
benchmark evaluation is not required to establish their exactness.
Nevertheless, different sampling couplings may yield different
realized scores on a finite evaluation set. We report benchmark
scores using one response per evaluated problem and benchmark-specific
grading of the final answer, retaining capped responses. The
aggregate score weights each problem equally, rather than weighting
each benchmark equally. In Figure~\ref{fig:muse-aggregate-score},
DFlash-2, Verify-16 Tree, and ZE are $57.37\%$,
$57.37\%$, and $57.22\%$, respectively. The MZE score is $56.51\%$,
approximately $0.71$ percentage points below ZE 
and $0.85$ percentage points below DFlash-2 and Verify-16 Tree,
using unrounded values. The latter difference corresponds to 18
fewer correct responses across 2,111 problems.

\begin{figure}[H]
    \centering
\includegraphics[width=\linewidth]{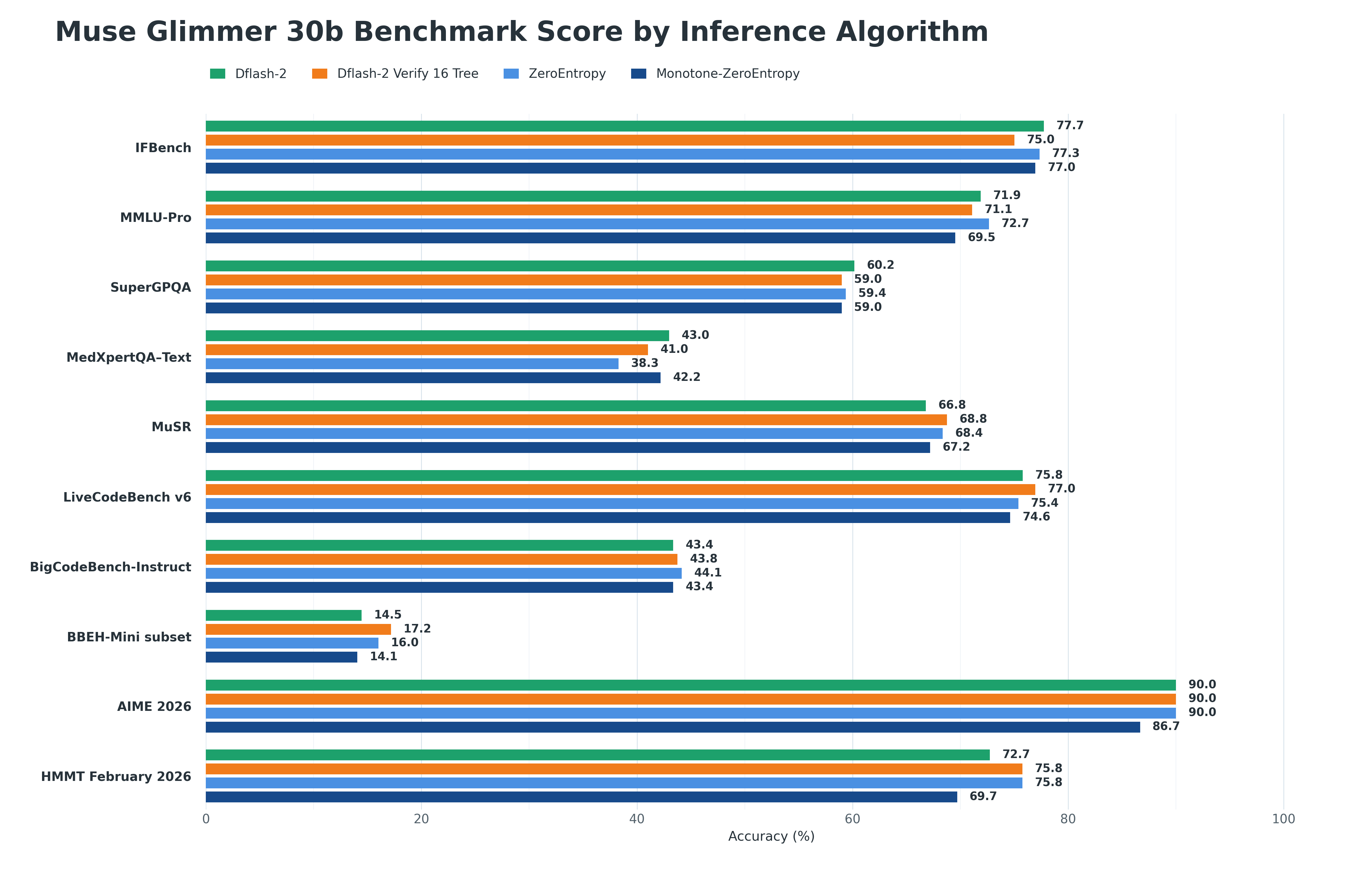}
    \caption{\textbf{Performance by benchmark.}
    Individual benchmark scores for the four labelled methods.
    Each benchmark contains 256 problems except AIME 2026 and HMMT
    February 2026, which contain 30 and 33 problems, respectively.
    A single correct answer changes the scores on these two
    benchmarks by $3.33$ and $3.03$ percentage points. Scores
    include capped responses.}
    \label{fig:muse-benchmark-scores}
\end{figure}

\paragraph{Performance by benchmark.}
Figure~\ref{fig:muse-benchmark-scores} reports the individual
benchmark scores. Across the eight benchmarks containing 256
problems, MZE's accuracy difference relative to DFlash-2 ranges
from $-2.34$ percentage points on MMLU-Pro to $+0.39$ percentage
points on MuSR, with identical scores on BigCodeBench-Instruct.
The larger percentage-point differences on AIME 2026 and HMMT
February 2026 correspond to small differences in the number of
correct answers. On AIME, MZE answers 26 of 30 problems correctly,
compared with 27 for DFlash-2 and Verify-16 Tree. On HMMT, MZE
answers 23 of 33 correctly, compared with 24 for DFlash-2 and 25
for Verify-16 Tree. A single additional correct answer changes
the scores on these benchmarks by $3.33$ and $3.03$ percentage
points, respectively. Given our current computational budget,
we evaluate one response per problem; additional independent
samples and mathematics benchmark editions would enable more
precise comparisons.
Appendix~\ref{app:muse-diagnostics} examines the increase in
acceptance length accompanying these speedups, changes in generation
length, and the frequency of reaching the token cap.

\subsection{Conclusion and Discussion}

Our work points at a critical challenge in speculative inference.  The entropy of the target model can be large, naturally incompressible, and therefore hard to speculate.  We provide a set of algorithms aimed at mitigating this challenge by exploiting the fixed random tape drawn during inference.  Moving forward, we hope to further understand the compressibility of the target distribution, how to train draft models that can exploit this compressibility, and how this may translate into faster speculative decoding.      

\section*{Acknowledgments}

MY and PL acknowledge support from the Defense Advanced Research
Projects Agency (DARPA) Artificial Intelligence Quantified (AIQ)
program under Cooperative Agreement HR00112520013.
CR acknowledges support from NIH under No.\ U54EB020405 (Mobilize);
NSF under Nos.\ CCF2247015 (Hardware-Aware), CCF1763315
(Beyond Sparsity), CCF1563078 (Volume to Velocity), and
1937301 (RTML); US DEVCOM ARL under Nos.\ W911NF-23-2-0184
(Long-context) and W911NF-21-2-0251 (Interactive Human-AI Teaming);
ONR under No.\ N000142312633 (Deep Signal Processing);
and Stanford HAI under No.\ 247183.
The views and conclusions expressed in this work are those of
the authors and do not necessarily reflect the policies or
endorsements of the U.S.\ Government.

\bibliography{iclr2026_conference}
\bibliographystyle{iclr2026_conference}
\newpage
\appendix 
\section{Acceptance and Generation Lengths}
\label{app:muse-diagnostics}

We examine acceptance lengths and response lengths on the End-to-End
battery described in Section~\ref{sec:muse-results}, comprising
2,111 prompts across ten benchmarks. All comparisons use a verification
budget of 16 positions, including the committed anchor and up to 15
proposed tokens. The statistics use a common cutoff of 32,000 generated
tokens and retain capped responses and final partial verification rounds.

\begin{figure}[!htbp]
    \centering
    \includegraphics[width=\linewidth]{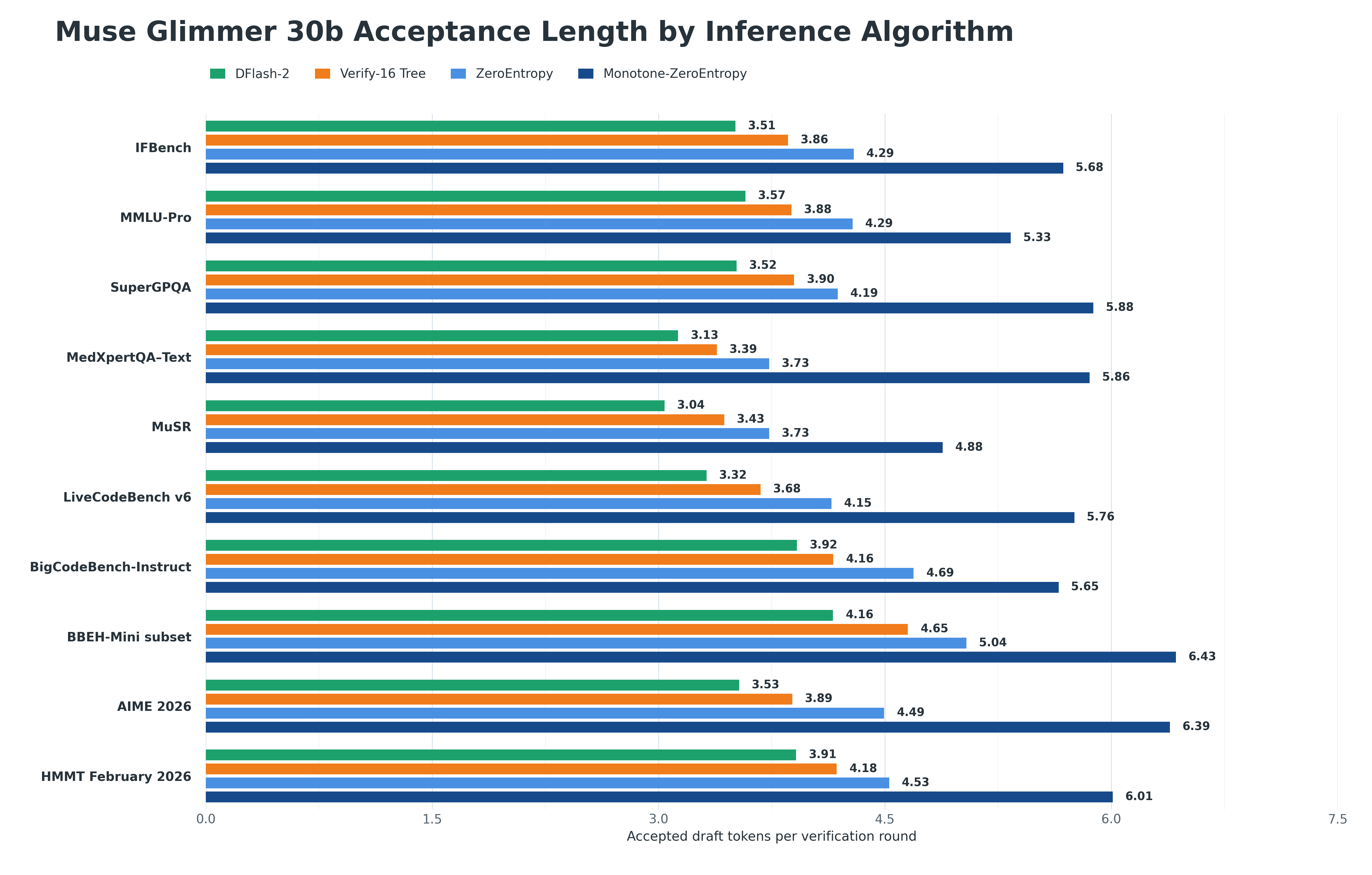}
    \caption{\textbf{Mean acceptance length.}
    Accepted draft tokens per verification round, excluding the
    committed anchor and bonus token. Each bar shows the corresponding
    benchmark mean.}
    \label{fig:muse-acceptance-length}
\end{figure}

\paragraph{Acceptance length.}
Figure~\ref{fig:muse-acceptance-length} reports the mean number of
accepted draft tokens per verification round, excluding the anchor and
bonus token. Within each benchmark, acceptance length is defined as the total
number of accepted draft tokens divided by the total number of
verification rounds. Averaging the ten displayed benchmark means equally yields
$3.56$, $3.90$, $4.31$, and $5.79$ accepted tokens for DFlash-2,
Verify-16 Tree, ZE, and MZE, respectively. The plotted ZE series indicates
increases of $21.1\%$ over DFlash-2 and $10.6\%$ over Verify-16 Tree.
MZE increases mean acceptance length by $62.5\%$ over DFlash-2 and
$48.3\%$ over Verify-16 Tree, with improvements on all ten benchmarks.
Relative to DFlash-2, the increase ranges from $44.2\%$ on
BigCodeBench-Instruct to $87.1\%$ on MedXpertQA--Text.

\begin{figure}[!htbp]
    \centering
    \includegraphics[width=\linewidth]{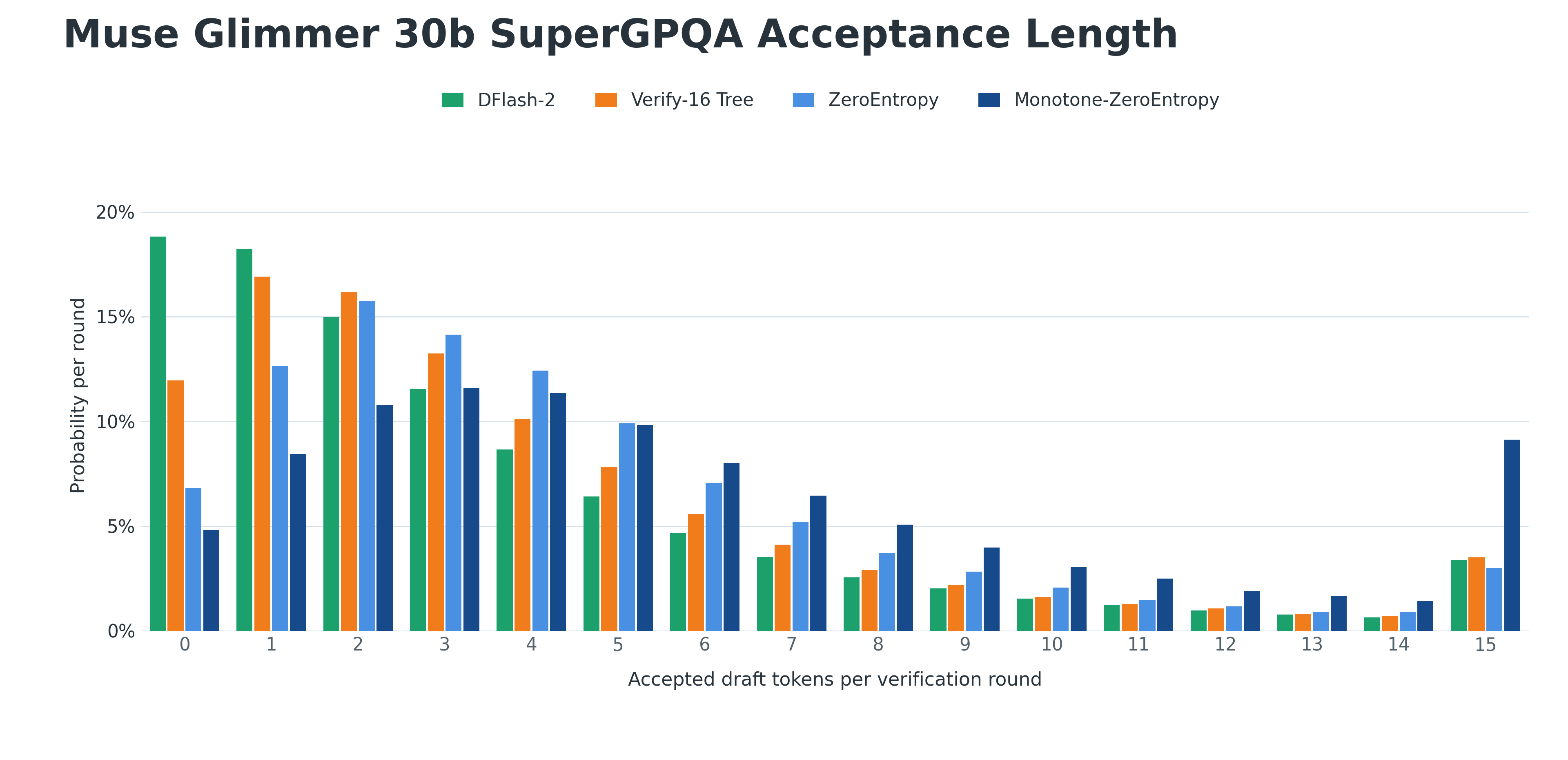}
    \caption{\textbf{Acceptance-length distribution on SuperGPQA.}
    Fraction of verification rounds accepting each possible number of
    draft tokens, from 0 to 15, excluding the bonus token. Each
    histogram is normalized by the number of represented rounds.}
    \label{fig:muse-acceptance-distribution}
\end{figure}

\paragraph{Acceptance-length distribution.}
Figure~\ref{fig:muse-acceptance-distribution} shows the distribution of
acceptance lengths on SuperGPQA. The fraction of rounds accepting zero
draft tokens is $18.8\%$ for DFlash-2, $12.0\%$ for Verify-16 Tree,
$6.8\%$ for ZE, and $4.8\%$ for MZE. The corresponding median acceptance
lengths are $2$, $3$, $4$, and $5$ tokens. ZE primarily reduces the
frequency of short acceptances, whereas MZE also increases the frequency
of long acceptances. MZE accepts at least ten draft tokens in $19.6\%$
of rounds, compared with $8.6\%$ for DFlash-2 and $9.0\%$ for Verify-16
Tree. Full-length acceptance of 15 draft tokens occurs in $9.1\%$ of
MZE rounds, compared with $3.4\%$, $3.5\%$, and $3.0\%$ for DFlash-2,
Verify-16 Tree, and ZE, respectively.

\begin{figure}[!htbp]
    \centering
    \includegraphics[width=\linewidth]{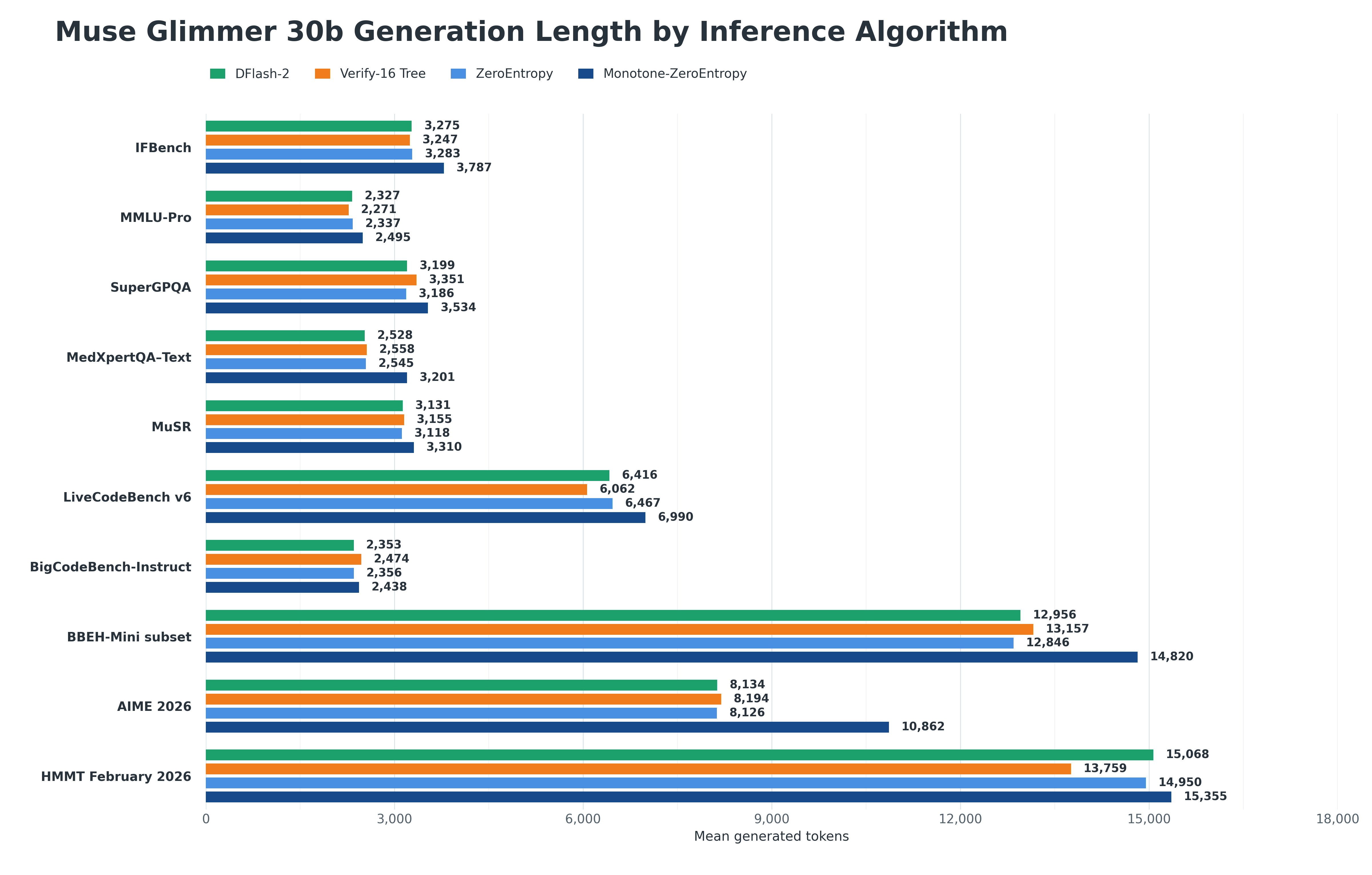}
    \caption{\textbf{Mean generation length.}
    Mean number of generated tokens per response, including reasoning
    and final-answer tokens, with a 32,000-token cutoff. Capped
    responses remain included.}
    \label{fig:muse-generation-length}
\end{figure}

\paragraph{Generation length.}
Figure~\ref{fig:muse-generation-length} reports mean generated tokens
per response, including reasoning tokens. The prompt-weighted means
of the plotted series are 4,739 for DFlash-2, 4,731 for Verify-16 Tree,
4,732 for ZE, and 5,315 for MZE. MZE generates longer responses
on average than DFlash-2 on all ten benchmarks and than Verify-16 Tree
on nine of ten. Relative to DFlash-2, the increase in mean response
length is $12.1\%$ across the full battery, ranging from $1.9\%$ on
HMMT February 2026 to $33.5\%$ on AIME 2026. At the 32,000-token cutoff,
29 DFlash-2 responses ($1.37\%$), 28 Verify-16 Tree responses
($1.33\%$), and 75 MZE responses ($3.55\%$) reach the token limit.

\paragraph{Acceptance length versus completion cost.}
Longer acceptances need not translate proportionally into faster
completion, since both the number of tokens committed per round and
the number of tokens generated per response matter. Across all
verification rounds, including the bonus token but excluding the
initial target token, DFlash-2, Verify-16 Tree, and MZE commit on
average $4.64$, $5.03$, and $6.90$ tokens per round, respectively.
Thus MZE commits $48.5\%$ more tokens per round than DFlash-2, but
also generates approximately $12.1\%$ more tokens.

\end{document}